\documentclass[journal]{IEEEtran}
\usepackage{cite}
\usepackage{amsmath}
\usepackage{graphicx} 
\usepackage{hyperref}
\usepackage{url}
\usepackage{tabularx}   
\usepackage{cuted}
\usepackage{caption}
\usepackage[switch]{lineno}
\usepackage{enumitem}
\setlist[enumerate]{leftmargin=0.5cm, labelindent=0cm}
\begin{document}
\newcommand{\methodname}{CuLaG-Net}
\title{\methodname{}: An Ultra Fast, Physically Grounded Network for Joint Curb, Lane, and Ground Detection from LiDAR}
\author{Si Tan, Zihan Yang, Nanjie Yu, Yuhang Wu, Zhoujia Li, Xi Cheng
\thanks{S.T*, Z.Y, N.Y, Y.W and Z.L are with Cepton, Inc. X.C is with Surgetrading LLC. *e-mail: sitan@alumni.stanford.edu; {\{zihan.yang, nanjie.yu, yuhang.wu, faithy.li}\}@cepton.com; xi@surgetrading.ai; \href{https://github.com/sitan0060/CuLaG-Net_public.git}{Github link}\\
}
}

\markboth{}{}



\maketitle

\begin{abstract}
We present \methodname{}, a single network that detects curbs, lane markings, and drivable ground jointly from one LiDAR scan in a single forward pass. The three tasks are usually solved in isolation, each with a specialized network, yet they describe one interdependent physical configuration. We observe that the local evidence distinguishing these structures is a physical signal expressed across the azimuth direction, recoverable by a one-dimensional operator running along the orthogonal axis, provided the cross-azimuth structure is supplied as explicit gradient inputs. This motivates an asymmetric two-stage design: a decoder-less 1D encoder that extracts most of the discriminative signal from each line independently, followed by a compact refiner that reintroduces coarse cross-line context to group local candidates into coherent structures. On public benchmarks, \methodname{} matches or exceeds specialized single-task baselines on each task, reaching lane F1 0.8854 on K-Lane, curb F1 0.8358 on 3D-Curb, and road IoU 0.961 on SemanticKITTI, while running at 1.65~ms per frame when predicting all three outputs jointly on our own higher resolution dataset, a small fraction of the cost of running three separate networks. Controlled experiments that degrade the two sampling axes independently show that each structure's robustness to coarser resolution is governed by its physical scale and continuity, not by the architecture. This is evidence for the broader principle the design embodies: that the right operator for a detection task can be read off from the physical signature of the structure being detected, its characteristic scale and orientation.
\end{abstract}


\section{Introduction}
\label{sec:intro}

Reliable detection of drivable space -- locating curbs, lane markings, and the ground plane itself -- underlies nearly every downstream module an autonomous vehicle depends on, from world model reconstruction to planner design. While camera-based approaches are viable, LiDAR is often preferred for this task because its measurements are largely unaffected by lighting and weather, and because it returns 3D geometric structure directly rather than inferring it from 2D appearance. The practical obstacle has rarely been whether LiDAR can support this task in principle; it has been whether a solution can do so within the latency and compute budget actually available onboard a vehicle, across the full range of road geometries a vehicle will encounter.

That obstacle, however, has been shaped as much by the sensors available at the time as by the detection task itself. The curb and lane detection literature reviewed in Section~\ref{sec:related} was developed almost entirely around a particular sensor regime: mechanically scanned, analog-detector LiDAR with a modest number of beams, in which the dominant difficulty is recovering structure from returns that grow sparse with range. Architectures built for this regime -- cylindrical voxelization, deep 3D segmentation backbones, projection to a bird's-eye-view (BEV) grid to recover apparent density -- are not generic solutions that happen to run on this hardware; they are solutions engineered specifically to compensate for it. The algorithm and the sensor have, in effect, already been co-designed, just implicitly, and in one direction only: the algorithm bent to the sensor's weaknesses.

That hidden dependence matters now because the sensor side is changing: modern LiDAR is far higher-resolution than the hardware these methods were built around. Recent industry specifications for long-range automotive LiDAR typically call for an angular resolution of $0.05^{\circ}$ to $0.2^{\circ}$ over a $90^{\circ}$--$120^{\circ}$ horizontal by $20^{\circ}$--$40^{\circ}$ vertical field of view (FOV)~\cite{fmcwbudget}, an order of magnitude finer than the beam spacing of the 64-beam sensors underlying SemanticKITTI and the curb-detection benchmarks discussed below~\cite{velodynespec}. Reaching that resolution with a single mechanically scanned channel is costly in acquisition time and channel count: sustaining $0.05^{\circ}$ resolution over a representative $90^{\circ}\times20^{\circ}$ FOV has been shown to require on the order of 100 simultaneously operating channels under one common ranging architecture~\cite{fmcwbudget}. The exact figure is architecture-specific, but the pressure it reflects is not: finer angular resolution over a fixed FOV demands proportionally more parallel channels, regardless of the ranging scheme used.

Meeting that channel-count pressure favors detector technologies that scale to large channel counts with a scalable analog capacity, and the industry has been moving toward exactly such detectors. Legacy avalanche photodiode (APD) receivers require discrete per-channel analog readout circuitry that scales poorly with channel count. Single-Photon Avalanche Diode (SPAD)-based direct time-of-flight (dToF) sensing instead produces a digital, photon-counting output on standard CMOS fabrication~\cite{daiautomotivelidar,spadbudget}, allowing channel count to scale in a manner closer to image-sensor manufacturing than to legacy analog LiDAR receivers. As LiDAR sensor designers, we are positioned to observe the resulting cost trend directly: production-volume bill-of-materials cost for SPAD-based dToF sensors has fallen substantially in recent years, projecting to a few hundred dollar range, hence dense, high-channel-count LiDAR is no longer confined to the expensive, low-volume category often assumed in the perception literature, but is quickly becoming a deployable default rather than a laboratory curiosity.

Taken together, these are not independent advantages of a nicer sensor so much as one type of sensor whose statistical character differs from the ones the existing literature was built around -- dense rather than sparse along both azimuth and elevation, digital and CMOS-scalable rather than analog-bound. Moving forward, treating perception architecture as separable from this shift is largely unexamined. Solutions designed to compensate for a sparsity this sensor no longer exhibits risk two distinct costs: The first is wasted computation -- a volumetric backbone built to recover structure from sparse returns spends capacity solving a problem the sensor has already solved for it. The second is a missed opportunity that is harder to notice precisely because it produces no error of its own: architectures never designed with dense azimuthal and elevation sampling in mind have no mechanism to exploit it, even where it is exactly the structure most informative for the task. We take the position that the perception design should instead be co-optimized with the sensor it targets, with the sensor's actual information distribution -- rather than habits inherited from a previous sensor generation -- determining where the network's capacity is spent.

We treat the question of how much of this detection task can be resolved from a one-dimensional dominant structure alone -- for ground, curb, and lane marking alike -- as a direct test of that position. We find that the discriminating evidence for all three is largely recoverable from a single dense pass along one image axis: a 1D operator, applied independently per line, already extracts the majority of the signal, leaving only coarse cross-line context for a small two-dimensional stage to supply. This reframes the detection problem. Rather than requiring a heavy volumetric or BEV backbone to fuse structure across the full scan, it can be resolved mostly within one dimension and merely refined in two -- a ``extract-then-refine'' decomposition in which the expensive part of the computation is spent where the sensor's information already is, and the two-dimensional part stays small. Crucially, this decomposition is not a generic architectural trick; it is co-optimized with the sensor's density. A 1D pass recovers most of the signal efficiently because the input is sampled densely enough. As angular resolution drops, that condition weakens and the strategy degrades -- an effect we demonstrate directly in the resolution-degradation study of Section~\ref{sec:resolution}. The relevant question for transfer to standard automotive LiDAR sensors is therefore not their beam count but whether the sampling density of the physical structure of interest is sufficient for this extract-then-refine decomposition to hold.

The main contributions of this work are as follows:

\begin{enumerate}
    \item \label{contrib:joint} \textbf{The first network to jointly detect ground, curb, and lane marking from a single LiDAR scan.} We introduce \methodname{}, to our knowledge the first published network to produce dense, per-pixel curb, lane marking and ground detections from a single LiDAR scan in one forward pass. These three structures are conventionally addressed separately, each with its own specialized architecture (Section~\ref{sec:related}), yet they share one geometric reference frame -- ground and curb are dominantly height-discontinuity signals and lane markings an intensity signal, but all three are meaningful only relative to where the ground lies -- which makes a single joint network the natural formulation rather than a convenience. We show this joint formulation does not trade accuracy for breadth: \methodname{} matches or exceeds specialized single-task baselines on each task individually (Section~\ref{sec:experiments}) in a single forward pass at 1.65~ms  per frame (604.4~FPS), a small fraction of the combined cost of three separate detectors.

    \item \label{contrib:rowwise} \textbf{An asymmetric, physically motivated architecture that resolves most of the task with a single 1D pass.} We observe that the local evidence distinguishing these structures is a physical signal expressed across the azimuth direction, and that it can therefore be recovered by a 1D operator running along the orthogonal axis, provided the cross-azimuth structure is supplied to it as explicit gradient inputs (Section~\ref{sec:method:signal}). This physical intuition motivates \methodname{}'s asymmetric two-stage design: a decoder-less 1D encoder that extracts most of the discriminative per-pixel evidence from each line independently, followed by a compact refiner that reintroduces only coarse cross-line context to group local candidates into coherent structures. Because the heavy lifting happens in the 1D stage before any 2D mixing, the refiner stays small, which is what keeps \methodname{} within the real-time budget of Contribution~\ref{contrib:joint}.
    
    \item \label{contrib:validation} \textbf{Validation on public benchmarks and a new high-resolution dataset.} We validate \methodname{} on K-Lane~\cite{klane} for lane detection and on the SemanticKITTI-derived 3D-Curb benchmark~\cite{curbnet} for curb detection, replicating each benchmark's established evaluation protocol against its representative state-of-the-art baselines~\cite{cylinder3d,klane}. Because no existing benchmark in this literature isolates ground/road quality alongside curb or lane labels, we retrain the curb baselines on the same data split and report their road/sidewalk IoU directly, providing a self-administered, apples-to-apples comparison rather than a number imported from an unrelated train/test split. To support independent verification we release 112~annotated high-resolution front-view (FV) frames -- each with per-pixel ground, curb, and lane labels alongside intensity and range, enabling lifting to 3D -- and a compiled inference module. We report ground, curb, and lane performance separately for our own high resolution dataset. Our dataset and re-annotated public datasets can be accessed \href{https://zenodo.org/records/21937924?token=eyJhbGciOiJIUzUxMiJ9.eyJpZCI6IjQ1MTljZDRkLWQ4ZmMtNGVjNy1hYTJjLTdmYmQzOTc5MGY0ZCIsImRhdGEiOnt9LCJyYW5kb20iOiJhZmIyOWFkN2Q1MmJhZjA4YmI5NDUxNGJhYWU4MTE2MCJ9.y61jDGjY6EadCF7jIxds1aKaNaMtsZDPZ2CpvZsTFukVGLUSAXyl7Y5Lsqfhaze8jnwJyfNbJ_RvEEECV-_FKg}{here}\cite{tan2026culagnet}.
\end{enumerate}


\section{Related Work}
\label{sec:related}

\subsection{Hand-crafted LiDAR curb and lane detection}
Early LiDAR curb detection relied on geometric rules over scan lines---height and angle thresholds, ring compression, and sliding-window or sliding-beam analysis---followed by curve fitting with RANSAC or Gaussian process  regression~\cite{wang2020,chen2015,hata2014,zhang2018}. Analogous hand-crafted pipelines detect lane markings by thresholding LiDAR intensity over a segmented ground surface~\cite{realtimecurblane}. These methods are interpretable and deploy easily on embedded hardware, but their reliability degrades in complex scenes such as intersections and roundabouts, and early-stage errors propagate to later
stages~\cite{apellaniz,curbnet}, requiring extensive per-scenario tuning. Our work retains a geometric operation only for the ground-height reference, but derives it in closed form from the measured range inside the network rather than as a separate hand-tuned detector.

\subsection{Learning-based curb detection}
Deep methods have surpassed hand-crafted pipelines in robustness and generalization~\cite{apellaniz}. A common strategy projects the point cloud to a 2D BEV or range image and applies a segmentation network~\cite{suleymanov2019,jung2021,apellaniz}; Suleymanov \textit{et al.}~\cite{suleymanov2019} and Jung \textit{et al.}~\cite{jung2021} infer visible and occluded curbs from BEV images, and Apell\'aniz \textit{et al.}~\cite{apellaniz} use a BEV segmentation network as the first stage of an annotation pipeline. Such projection can discard height information that is central to distinguishing curbs~\cite{curbnet}. To preserve 3D structure, CurbNet~\cite{curbnet} segments the raw point cloud with a cylindrical-voxel 3D backbone and a multi-scale channel-attention module,
and LCDeT~\cite{lcdet} applies a transformer to voxelized clouds. These methods target the beam-limited regime and carry the corresponding computational cost. We instead exploit the azimuthal density of the FV to replace the volumetric backbone with a pseudo-2D 1D encoder --
one that convolves along the elevation axis while receiving the orthogonal azimuthal height gradient as an input channel -- followed by a light 2D refiner, retaining height information as an explicit input channel.

\subsection{Learning-based LiDAR lane detection}
LiDAR lane detection has been comparatively underexplored, in part due to the historical scarcity of public datasets~\cite{klane}. K-Lane \cite{klane} provides the first large-scale benchmark, with BEV lane annotations over more than 15K frames, and introduces a global-feature-correlator baseline; subsequent work refines lane prediction with a row-wise BEV feature-correlation formulation~\cite{rowwiselane} and extends annotation to surround-view 3D~\cite{lisv3dlane}. The idea of resolving lane structure along image rows is itself well established in the camera literature, where row-anchor formulations classify lane position per-row for real-time detection~\cite{qin2020ultra}; we share the line-wise concept but apply with information from the orthogonal axis, hence achieving a pseudo 2D effect from 1D operation. The motivation is from the within-row physical information argument of Section~\ref{sec:method:signal} rather than from efficiency alone. We operate directly on the dense FV range and intensity image and exploit line-wise coherence in the raw height and intensity signal, jointly with curb and ground, in a single lightweight network. We adopt the K-Lane F1 protocol for our lane evaluation.

The major public automotive datasets --- KITTI~\cite{kitti}, SemanticKITTI~\cite{semantickitti}, and nuScenes~\cite{nuscenes}, lack curb annotations~\cite{curbnet,apellaniz}. Recent efforts add them: Bai \textit{et al.}~\cite{bai2022} and CurbNet~\cite{curbnet} extend SemanticKITTI with curb labels (the 3D-Curb benchmark), which also inherits SemanticKITTI's native ground-related classes (road, sidewalk, terrain), Jung \textit{et al.}~\cite{jung2021} release BEV curb labels, and Apell\'aniz \textit{et al.}~\cite{apellaniz} generate curb pre-annotations to reduce manual labeling time. All target 64-beam-class sensors and label a single curb category, typically without joint lane or ground annotation in a unified FV representation. We contribute a high-angular-resolution FV dataset with per-pixel ground, curb, and lane labels, retaining intensity and range so that labels can be lifted to 3D.

\subsection{Efficiency-oriented LiDAR perception}
A parallel line of work pursues real-time LiDAR perception through lightweight range-image or BEV networks, including representations engineered so that the target structure becomes prominent and a small model suffices---e.g., altitude-difference images for annotation-free curb detection~\cite{ma2025annotation}. Our method shares this efficiency motivation but locates the saving differently: in identifying which axis of LiDAR resolution carries the relevant signal, and in deriving the ground-height reference geometrically from range inside the network so the learned capacity is spent on curb and lane refinement rather than on re-deriving geometry the sensor already measures.

\section{Method}
\label{sec:method}

\subsection{A signal-level view: line-level local structure}
\label{sec:method:signal}
Before describing the network, we make the observation that motivates its design: that the \emph{local} evidence distinguishing ground, curb, and lane marking is expressed across the azimuth direction and is recoverable from a one-dimensional view of the data. The simplest way to see this is to look at a single horizontal scan line of the FV image as a 1D signal and ask what each structure looks like along it.

\begin{figure}[tbh!]
  \centering
  \includegraphics[width=\columnwidth]{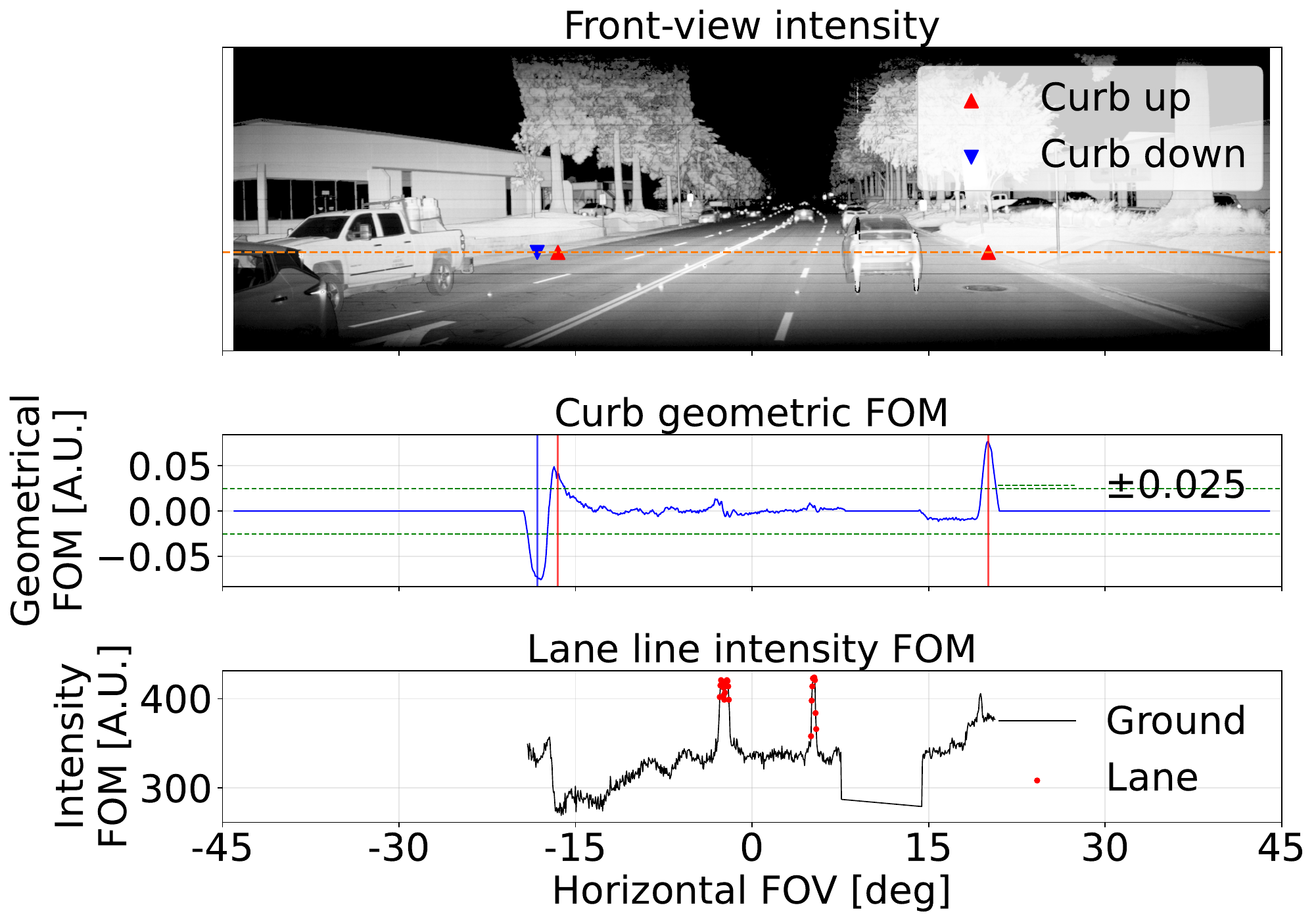}
  \caption{Within-row signal signatures of curb, and lane marking along a single FV scan row. Each trace is classically preprocessed only to make the signature legible.}
  \label{fig:row_signatures}
\end{figure}

Consider one scan row crossing open ground, a curb, and a painted lane marking. Ground, once its large-scale height variation along the row is accounted for, is a smooth, slowly varying baseline. A curb is a localized \emph{step} in ground-relative height: scanning along the row, the height rises (or falls) sharply over a short azimuthal span, while the range varies smoothly across the same span -- a height discontinuity without a corresponding depth discontinuity. A lane marking is not a geometric feature at all but an \emph{intensity} feature: a short, locally elevated run of reflectance sitting on the otherwise smooth intensity profile of the road surface. Each of the three thus has a distinct, human-recognizable signature that is fully expressed along a single row, before any comparison across rows is made.

The traces in Fig. ~\ref{fig:row_signatures} have been classically preprocessed -- the slow height envelope is removed so the ground baseline flattens, and the signal is denoised. What the preprocessing does is compensate for the limited capacity of a hand-crafted algorithm,  which cannot by itself absorb the height variation and noise that a human visual system handles effortlessly. Classical rule-based pipelines for curb and lane extraction therefore lean on exactly this kind of normalization -- envelope subtraction, sliding-window background removal, gradient thresholding along the row -- and such pipelines have a long history~\cite{wang2020,chen2015,hata2014,realtimecurblane}, though they are not usually framed as one-dimensional, within-row problems.

This observation is what we build on. If a modest classical operator with hand-crafted preprocessing can recover these local signatures, and a human can recover them with none, then the separating evidence is unambiguously present and local: what limits the classical detector is capacity and brittleness, not missing evidence. A learned 1D encoder can subsume the preprocessing -- internalizing envelope removal, denoising, and feature extraction into a single jointly optimized operator -- and so should it match the classical detector while degrading far more gracefully where hand-tuned rules fail.

A second kind of information, however, lives in no single line: whether a local candidate belongs to a coherent structure. Lane dashes and curb lines are confirmed only by their continuity along their length, across many lines -- a longitudinal context with a physical scale of its own. This suggests a division of labor, which we adopt as physical intuition rather than proven mechanism: a 1D operator proposes local candidates from the evidence along each line, and a second stage confirms them by supplying the cross-line context that groups proposals into structures. This is why \methodname{} treats 1D line processing as the primary computation and delegates only coarse cross-line refinement to Stage~2.

How that 1D operator is oriented is the design's central trick. The key is not which axis carries the evidence, but that the operator runs in 1D along one axis while receiving orthogonal information from the other as an input channel. Any discriminating quantity that varies across one axis can be precomputed once and handed to the operator, freeing it to run along the perpendicular axis and accumulate structure there. The operator is then strictly 1D in computation yet sees two-dimensional structure, keeping the cost small. We call this the pseudo-2D property, and it is what lets Stage~1 be a genuinely 1D encoder without discarding either axis. The remainder of this section makes the architecture concrete; Section~\ref{sec:resolution} returns to these two kinds of information and separates them by degrading the two sampling axes independently.

\subsection{Overview}
\label{sec:method:overview}
\begin{figure*}[t]
  \centering
  \includegraphics[width=\textwidth]{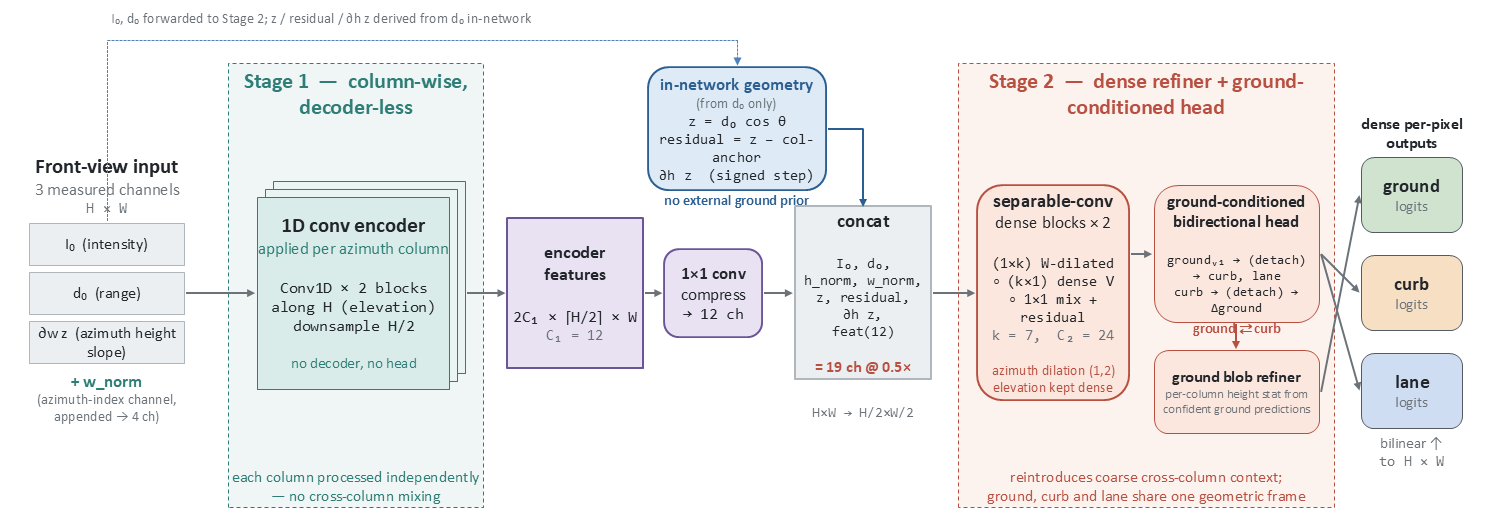}
  \caption{\methodname{} architecture. A decoder-less column-wise 1D encoder (Stage~1) extracts within-column features independently per azimuth column, along the elevation axis, using an azimuthal height-gradient input channel for transverse context; a compact separable-convolution refiner (Stage~2) reintroduces coarse cross-column context and emits dense ground, curb, and lane-marking predictions. Ground height is derived geometrically from range inside the network.}
  \label{fig:architecture}
  \vspace{-.25cm}
\end{figure*}
\methodname{} takes a single LiDAR scan, rendered as a dense FV image with input described by Eq. \ref{eq:input}, and produces dense per-pixel ground, curb, and lane-marking predictions in one forward pass. Its design follows directly from the signal-level view of Section~\ref{sec:method:signal}: because the local discriminating evidence is recoverable by a 1D operator, the network is split into an asymmetric two-stage pipeline (Fig. ~\ref{fig:architecture}). Stage~1 is a decoder-less 1D encoder that processes each column of the image independently along the $H$ (elevation) axis, while the local cross-azimuth structure is supplied to it as an explicit gradient channel (Section~\ref{sec:method:input}); it extracts the local per-pixel evidence without mixing across columns. Stage~2 is a compact dense 2D refiner that reintroduces coarse cross-column context to group and confirm these local candidates into final predictions for all three tasks; it is also where the geometric ground-height channels enter (Section~\ref{sec:method:ground}), so that ground is derived from range inside the network rather than supplied externally. Because Stage~1 has already resolved most of the local signal before any 2D mixing occurs, Stage~2 can be small, which is what keeps the whole network within the real-time budget reported in Section~\ref{sec:experiments}.

\subsection{Input representation}
\label{sec:method:input}
We represent each scan as a dense FV image of height $H$ (one row per beam, the vertical / elevation axis) and width $W$ (azimuthal samples per row, the horizontal axis), preserving the sensor's native row and column sampling rather than re-projecting to a BEV grid. Each pixel carries only three directly measured channels,
\begin{equation}
\mathbf{x} = [\,I_0,\; d_0,\; \partial_w z\,],
\label{eq:input}
\end{equation}
where $I_0$ is intensity and $d_0$ is range. The third channel, $\partial_w z$, is the \emph{horizontal} slope of geometric height: from the range $d_0$ we form a geometric height reference $z = d_0\cos\theta$, where $\theta$ is the per-row elevation angle across the vertical FOV, and take its discrete gradient along the azimuthal axis $w$ (a centered finite difference with a fixed pixel offset, clamped at the boundary). A curb appears as a localized step in $\partial_w z$, so presenting this azimuthal gradient explicitly lets the 1D encoder access the transverse local structure even though it never convolves across azimuth itself. Pairing an $H$-axis operation with a $W$-axis gradient input is what makes the 1D stage effectively two-dimensional in the information it sees while remaining strictly 1D in computation -- the pseudo-2D property we return to in Section~\ref{sec:method:stage1}. 
\subsection{Geometric ground-height reference}
\label{sec:method:ground}
Distinguishing curb and drivable ground from elevated clutter needs a notion of height above the local ground surface. Rather than consume an externally supplied ground estimate, or re-derive the surface with dedicated network capacity, \methodname{} computes a geometric height reference directly from the range it already measures. For each pixel we form $z = d_0\cos\theta$, the same geometric height the vertical scan geometry implies, fed continuous and unthresholded. Because $z$ is a smooth function of range alone it is defined everywhere and requires no segmentation, no learned prior, and no sensor-side front-end.

From this reference the network derives two ground-context channels, both supplied to Stage~2 (Section~\ref{sec:method:stage2}). The first is a per-column height \emph{residual}: we anchor an expected-ground height per azimuth column from a low percentile of $z$ within a trusted near-field row band -- close range, where returns are near-certain and elevated obstacles are rare -- and subtract it, giving height \emph{above local expected ground}. The residual is large for a car sitting on the road but small for a driveway that rises as a smooth continuation of the ground, so it rejects elevated surfaces while sparing gentle slopes. The second is a signed \emph{vertical} height step $\partial_h z$ taken along the elevation axis, which spikes at height discontinuities such as the sharp basal cliff of a parked car; its sign distinguishes a downward cliff (clutter) from an upward ramp (ground), supplying edge evidence the refiner propagates inward. Both are computed on the fly from $d_0$ at the Stage~2 raster resolution, adding no external dependency and negligible cost. 

\subsection{Stage~1: line-wise 1D encoder}
\label{sec:method:stage1}
Stage~1 augments the input with a normalized azimuth-index channel $w_{\text{norm}} \in [-1,1]$ (giving the encoder a sense of horizontal position without any cross-column mixing) and then processes each of the $W$ azimuth columns independently as a 1D signal of length $H$ along the elevation axis. Concretely, the $W$ columns of a batch are flattened into the batch dimension, so every column passes through the same 1D convolutional encoder in isolation. The encoder is a small stack of 1D convolution blocks with a single $2\times$ downsampling along $H$, producing a feature map of $2C_1$ channels at half elevation resolution, $2C_1 \times \lceil H/2 \rceil \times W$ (with $C_1=12$, i.e.\ $2C_1=24$ output channels, in our configuration). Crucially, Stage~1 has no decoder and no prediction head of its own: it emits only encoder features, leaving all spatial fusion to Stage~2. This is the structural commitment behind the within-column claim -- by the time these features leave Stage~1, the majority of the per-pixel curb and lane evidence has been extracted without the network ever having looked across columns. The one piece of transverse information it does use arrives as an input channel, not through convolution: the azimuthal height gradient $\partial_w z$ of Eq.~\eqref{eq:input} lets each column's 1D pass react to across-azimuth structure -- the pseudo-2D property noted in Section~\ref{sec:method:input} -- while the computation stays strictly 1D.

\subsection{Stage~2: dense cross-column refiner}
\label{sec:method:stage2}
Stage~2 reintroduces cross-column context, but only coarsely and cheaply. The Stage~1 features are first compressed by a $1\times1$ convolution from $2C_1$ to $12$ channels, then concatenated with the interpretable and geometric channels the refiner needs: intensity $I_0$, range $d_0$, the two normalized coordinate channels $h_{\text{norm}}, w_{\text{norm}}$, the geometric height reference $z$ and its per-column residual, and the signed vertical height step $\partial_h z$ (Section~\ref{sec:method:ground}). This forms a $19$-channel raster. To keep the refiner inexpensive, the stack is processed at half resolution in both dimensions (e.g.\ $520\times1600 \rightarrow 260\times800$). 
The refiner body is a stack of separable 2D context blocks, each of which mixes spatially using a depthwise horizontal ($1\times k$) convolution followed by a depthwise vertical ($k\times1$) convolution ($k=7$) and a $1\times1$ pointwise channel mix, wrapped in a residual connection. Separating the 2D context into 1D horizontal and vertical passes is far cheaper than a full $k\times k$ convolution while still supplying the coarse cross-column context needed to disambiguate and denoise the column-wise features. The horizontal (azimuth) pass is additionally dilated on a per-block schedule while the vertical pass is kept dense, widening azimuthal reach -- enough to see a curb several columns away and suppress ground leaking laterally past it -- without coarsening elevation, to which the thin lane structures are sensitive.

The dense head is ground-conditioned rather than emitting the three tasks from one shared layer. It first predicts ground, then conditions the curb and lane logits on that (detached) ground estimate, and finally applies a residual correction back to ground from the predicted curb, encoding ``ground should not extend past the curb'' as a learned rather than hard constraint. A final lightweight refinement suppresses residual false-positive ground blobs (car roofs, hoods) that sit well above a per-column height statistic drawn from the network's own confident ground predictions. The three per-pixel logit maps -- ground, curb, and lane marking -- are then bilinearly upsampled back to the full input resolution $H\times W$. The refiner is intentionally compact -- $C_2=24$ channels, two context blocks -- which is feasible only because Stage~1 has already done most of the detection work.

\subsection{Training}
\label{sec:method:training}
We train \methodname{} in two stages that mirror its architecture. In the first stage we pretrain the column-wise encoder with a temporary auxiliary head that predicts ground, curb, and lane masks, supervising the encoder to extract task-relevant line features; this auxiliary head is discarded afterward. In the second stage we freeze the pretrained encoder (holding its batch-normalization statistics fixed) and train only the feature-compression layer, the Stage~2 refiner, and the three-task dense head on the ground, curb, and lane targets.

Both stages address the severe foreground--background imbalance of the curb and lane masks. The ground term uses a binary cross-entropy loss with a dynamically computed positive weight, set per batch to the negative-to-positive ratio and capped to bound the gradient. The curb and lane term adds a focal Tversky loss to this weighted cross-entropy,
\begin{equation}
\mathcal{L}_{\text{curb, lane}} = \tfrac{1}{2}\,\mathcal{L}_{\text{BCE}} + \tfrac{1}{2}\,\mathcal{L}_{\text{FT}},
\end{equation}
with the Tversky term weighting false positives more heavily than false negatives ($\alpha=0.8$, $\beta=0.2$) and a focusing exponent $\gamma=1.33$, which together discourage the thick, diffuse curb predictions that a plain cross-entropy loss tends to produce on edge-like targets. Finally, because the lane head is prone to over-relying on intensity as an easy shortcut, we apply an intensity-only treatment during training that randomly attenuates the $I_0$ channel per sample while leaving all geometric channels intact, so the network can still use intensity evidence but cannot become dependent on it.

\section{Datasets and Evaluation Protocol}
\label{sec:datasets}

Our evaluation is deliberately structured in two tiers, because the paper makes two different kinds of claim that call for two different kinds of evidence. The first claim is comparative -- that \methodname{} is competitive with, or better than, task-specialized baselines -- and it must be verifiable by anyone; we therefore establish it entirely on public benchmarks. The second claim is about the resolution regime -- that the discriminative information for curbs and lane markings is concentrated within the scan row, and that this is the axis that matters -- and testing it requires angular resolution that the standard public LiDAR datasets, recorded with 64-beam sensors, simply do not have. We therefore establish it on a high-resolution dataset of our own. We are explicit about this division of labor throughout, and we discuss its reproducibility implications in Section~\ref{sec:datasets:repro}.

\subsection{High-resolution Cepton Ultra dataset}
\label{sec:datasets:ours}
Our primary dataset is collected with a Cepton Vista Ultra LiDAR, a SPAD direct-time-of-flight sensor with a uniform angular resolution of $0.05^\circ \times 0.05^\circ$ and a nominal detection range of $300$~m on a $10\%$-reflectivity target under $100$~klx ambient illumination~\cite{cepton}. The sensor's horizontal FOV is configurable between $80^\circ$--$120^\circ$ depending on application, over a vertical FOV of $22-25^\circ$ (depending on packaging). This wide-horizontal, narrow-vertical geometry is the automotive norm rather than a peculiarity of this sensor~\cite{fmcwbudget}.

The dataset comprises 1540 frames spanning four scene types chosen to exercise the three output tasks both jointly and in isolation: highway (free-flowing, lane-marked), suburban local roads, residential streets (curbs but typically few lane markings), and dense city roads. This composition is deliberate. Residential streets expose the limitation of curb-dominate detector -- and it motivates a single network that produces ground, curb, and lane outputs together rather than three separate detectors. Ground truth is produced by an automatic labeling pass followed by human cleanup and quality-assurance inspection, yielding high-quality dense per-pixel labels for road, curb, and lane marking. Consistent with our deployment setting, we label and evaluate ground as the drivable road surface only, we do not annotate sidewalks or off-road terrain.

\subsection{Public benchmarks}
\label{sec:datasets:public}
We evaluate each task on the most established public benchmark for that task, retraining \methodname{} on each.

For \textbf{lane markings} we use K-Lane~\cite{klane}, the standard public LiDAR lane-detection benchmark, and adopt its lane F1 protocol which tolerates up to one pixel deviation between the prediction and ground-truth labels. K-Lane's labeling and training are done in the BEV, unlike our method (\methodname{}), which operates in the FV. To better suit this setting, we generate new ground-truth labels in the FV for model training and validating.

For \textbf{curbs} we use the 3D-Curb dataset~\cite{curbnet}, currently the largest and only 3D-annotated curb benchmark, built by adding a curb class to SemanticKITTI. We adopt its tolerance-based point-wise precision, recall, and F1 protocol and compare against CurbNet as the published baseline. Because \methodname{} predicts in the FV image while 3D-Curb is scored on points, we exploit the fact that each FV pixel retains its raw $(x,y,z)$ coordinates: we map predicted curb pixels back to their originating points and score in the BEV domain, so the comparison is made in the benchmark's native representation. 

For \textbf{ground} we use SemanticKITTI~\cite{semantickitti}, scoring the road class (label~$40$) only, by Intersection-over-Union, to match our drivable-road-only definition; we exclude sidewalk, parking, and terrain so that the public-benchmark ground task and our own use an identical class definition.

\subsection{Metrics}
\label{sec:datasets:metrics}
We adopt each benchmark's native metric for its task and mirror the same metric on our own data, so that the per-task columns are directly comparable across datasets: Intersection-over-Union for ground, tolerance-based precision/recall/F1 for curbs, and lane F1 for lane markings. The tolerance-based scores for the thin structures (curbs and lane markings) follow the same construction the public benchmarks use, in which a predicted point counts as correct if a ground-truth point lies within a fixed structuring element -- a small pixel/kernel neighborhood -- of it, and vice versa. For curbs and lane markings on our own Cepton Ultra data we report two scores of the same predictions: a strict single-pixel (zero-tolerance) F1, and a lenient F1 computed under the same neighborhood the corresponding benchmark uses. This mirrors the public protocol exactly -- for 3D-Curb, the benchmark's native point-wise protocol -- so that the Cepton Ultra columns are read on the same footing as the public ones, with no dataset-specific tolerance convention. In Table~\ref{tab:joint}, the bold figure is the lenient score and the plain figure the strict single-pixel score.
On the Cepton Ultra data we additionally report all three tasks on the same frames, which the per-task public benchmarks cannot, since each covers only one task; this joint evaluation is what substantiates the claim that a single network produces ground, curb, and lane outputs simultaneously (Section~\ref{sec:experiments}). The choice of tolerance neighborhood is not incidental to these scores -- it is in fact the largest single lever on the reported F1 -- and we return to it, together with a range-dependent refinement of the tolerance, in the analysis of Section~\ref{sec:resolution}.

\subsection{Reproducibility and data availability}
\label{sec:datasets:repro}
The Cepton Ultra dataset\cite{tan2026culagnet} underlies a commercial perception product and cannot be released in full. Rather than treating this as a caveat, we state our position plainly: withholding proprietary training data while publishing methods and results on it is standard practice across machine-learning research with a commercial basis -- large language models and many industrial perception systems are reported the same way -- and it does not by itself compromise the scientific claims, provided those claims are also anchored to reproducible evidence. We anchor them in two ways. First, every \emph{comparative} claim is established on fully public benchmarks (Section~\ref{sec:datasets:public}), so the central question of whether the architecture is competitive can be checked independently. Second, we release a $112$-frame evaluation subset drawn from the same four-scene distribution as the full dataset (test split, for inference only), so that the data characteristics and label quality behind our high-resolution results are open to inspection. 

\begin{table}[tbh!]
  \centering
  \small
  \begin{tabularx}{\columnwidth}{l c c c X}
    \hline
    Dataset & Sensor & Frames & Tasks & Role \\
    \hline
    Cepton Ultra (full) & $0.05^\circ$ & 1540 & G/C/L & training \\
    Cepton Ultra (sub) & $0.05^\circ$ & 112 & G/C/L & inspection \\
    K-Lane & OS1-64 & 7654 & L & L parity \\
    3D-Curb & HDL-64E & 7093 & C & C parity \\
    SemKITTI (road) & HDL-64E & 7093 & G & G parity \\
    \hline
  \end{tabularx}
  \caption{Datasets and their role in the two-tier evaluation.}
  \label{tab:datasets}
\end{table}

\section{Experiments}
\label{sec:experiments}

This section establishes the comparative claim of Contribution~\ref{contrib:joint}: that casting curb, lane-marking and ground detection as a single joint problem costs nothing in per-task accuracy, while costing far less in compute than running three specialized detectors. Consistent with the two-tier protocol of Section~\ref{sec:datasets}, every per-task comparison against published baselines is made on the public benchmark native to that task, so that it is independently reproducible; the joint behavior and the per-scene structure, which no single-task public benchmark can exhibit, are reported on the high-resolution Cepton Ultra data. We defer the resolution-degradation study and the component ablations to Section~\ref{sec:resolution}.

\subsection{Per-task parity on public benchmarks}
\label{sec:experiments:parity}
We retrain \methodname{} separately on each public benchmark and evaluate it under that benchmark's own protocol, comparing against the strongest published results for the task.

\paragraph{lane markings (K-Lane)} Table~\ref{tab:lane} reports lane F1 on the K-Lane test set under the benchmark's native protocol alongside each method's reported frame rate. The published field spans a wide range, from the heuristic baseline through the projection- and transformer-based learned detectors; the strongest published methods, LLDN-GFC~\cite{klane}, RLLDN-LCR~\cite{rowwiselane}, and LLFormer4D~\cite{llformer4d}, cluster near an F1 of $0.82$. \methodname{} reaches $0.8854$, placing it above this leading group while, as Section~\ref{sec:experiments:latency} shows, running at a fraction of their per-frame cost.

We use the same F1 protocol as K-Lane, which tolerates up to one pixel of deviation between prediction and label. After training on labels in the image view, the point cloud is rasterized into the BEV view using the same scope as K-Lane. A prediction is a true positive if its 3$\times$3 neighborhood (centered on the predicted grid) contains at least one positive label. A label is a false negative if its 3$\times$3 neighborhood contains no positive prediction.

\begin{table}[tbh!]
  \centering
  \small
  \begin{tabularx}{\columnwidth}{X c c c}
    \hline
    Method & F1 & FPS$^{\dagger}$ & Input grid \\
    \hline
    Heuristic~\cite{klane}      & 0.2640 & 9.10  & 1152$\times$1152 \\
    SCNN~\cite{pan2018spatial}  & 0.7160 & 15.50 & 1640$\times$590 \\
    LLDN-GFC~\cite{klane}       & 0.8210 & 5.70 & 1152$\times$1152 \\
    RLLDN-LCR~\cite{rowwiselane}& 0.8274 & 6.30 & 1152$\times$1152 \\
    LLFormer~\cite{llformer4d}  & 0.7370 & 35.90 & n/r \\
    LLFormer4D-tiny~\cite{llformer4d} & 0.7478 & 27.60 & n/r \\
    LLFormer4D~\cite{llformer4d} & 0.8239 & 16.03 & n/r \\
    \hline
    \methodname{} (ours)       & \textbf{0.8854} & \textbf{1712.2} & 64$\times$1024 \\
    \hline
  \end{tabularx}
  \caption{lane-marking detection on the K-Lane test set (F1). Baseline figures and frame rates are as reported by Hu~\emph{et al.}~\cite{llformer4d}. \methodname{} figures are our retraining under the K-Lane protocol. n/r = not reported. {\footnotesize $^{\dagger}$As reported by the original authors on different hardware; indicative only.}}
  \label{tab:lane}
\end{table}

\paragraph{Curbs (3D-Curb)} Table~\ref{tab:curb} reports point-wise precision, recall, and F1 on the 3D-Curb benchmark against its published baselines, spanning the three manual-feature methods and the deep-segmentation models 3D U-Net, Cylinder3D, and CurbNet~\cite{curbnet}. As elsewhere in this section, we use the benchmark's native zero-tolerance protocol. \methodname{} attains 0.8207/0.8515/0.8358 (P/R/F1), F1 is less than 0.007 behind CurbNet (the strongest published baseline on this benchmark). \methodname{} reaches this result at 1712.2~FPS (0.584 ms/frame) -- over 82x CurbNet's own reported 20.69 FPS ~\cite{curbnet}  -- so the near-parity accuracy comes at a fraction of the inference cost (frame rates compared as published, on different hardware, per the caveat mentioned in Section ~\ref{sec:experiments:latency}; the gap here is large enough to remain informative regardless).

CurbNet is the natural point of comparison among the six baselines: it is the strongest of them by a wide margin, its authors also curated the 3D-Curb benchmark itself, and -- unlike the other five -- it additionally reports a tolerance-based score, a four-point sweep from 0.05 m to 0.2 m. That lets us make a second, tolerance-matched comparison against CurbNet that the other five baselines do not permit, since they report no tolerance-based score, hence we keep it out of Table ~\ref{tab:curb}. Sweeping the decision threshold to maximize the lenient-fixed 0.1 m F1 gives 0.9250 (P=0.9224, R=0.9276), within roughly 0.005 of CurbNet's own 0.10 m-tolerance figure ($\approx0.9295$; their paper does not specify whether it is a strict or multiplicity-tolerant match, so we report this as close rather than as a precise ranking).

A more recent annotation-free method~\cite{ma2025annotation} reports strong curb F1 but on the KITTI 3D curb dataset and under a larger fixed tolerance, without a point-wise (zero-tolerance) score; it is therefore not directly comparable to the 3D-Curb, zero-tolerance protocol used here, and we do not tabulate it.

\begin{table}[tbh!]
  \centering
  \small
  \begin{tabularx}{\columnwidth}{X c c c l}
    \hline
    Method & Prec. & Rec. & F1 & FPS$^{\dagger}$ \\
    \hline
    Zhang~\cite{zhang2018road}       & 0.6854 & 0.6564 & 0.6053 & n/r$^{\ddagger}$ \\
    Sun~\cite{sun2019lidar}         & 0.6878 & 0.6864 & 0.6297 & n/r$^{\ddagger}$  \\
    Wang~\cite{wang2020speed}        & 0.7209 & 0.7013 & 0.6973 & 14 \\
    3D U-Net~\cite{cicek2016unet}    & 0.7695 & 0.7492 & 0.7592 & n/r  \\
    Cylinder3D~\cite{cylinder3d} & 0.8049 & 0.8038 & 0.7942 & n/r \\
    PVKD~\cite{hou2022pvkd} & 0.8125 & 0.8089 & 0.8025 & $\sim$2$\times$\cite{cylinder3d} \\
    CurbNet (w/)~\cite{curbnet}     & \textbf{0.8292} & \textbf{0.8567} & \textbf{0.8427} & 20.69 \\
    \hline
    \methodname{} (ours)      & 0.8207 & 0.8515 & 0.8358 & \textbf{1445.4} \\ 
    \hline
  \end{tabularx}
  \caption{Curb detection on the 3D-Curb benchmark: zero-tolerance point-wise precision, recall, and F1. Baseline figures are from the 3D-Curb benchmark~\cite{curbnet}. Zhang and Sun (marked by$^{\ddagger}$) report single-threaded CPU timings on a 32-beam sensor so their rates are not hardware-comparable to the GPU methods. Cylinder3D's~\cite{cylinder3d} 10~FPS number is from nuScenes dataset, hence n/r. n/r = not reported or not comparable.
  {\footnotesize $^{\dagger}$As reported by the original authors on different hardware; indicative only.}}
  \label{tab:curb}
\end{table}

The network configuration here also differs from the Cepton Ultra configuration used elsewhere in this paper: SemanticKITTI's 64-beam sensor samples the vertical field at roughly 0.42° per row, close to an order of magnitude coarser than the Cepton Ultra's native 0.05°. At that resolution, Stage 1's default elevation-axis pooling discards a much larger fraction of an already-sparse signal, so we retune Stage 1 to a single block (no elevation pooling) and widen it accordingly, and keep Stage 2's raster resolution full along elevation while only coarsening azimuth. Both changes follow directly from this paper's own position that perception capacity should be co-optimized with the sensor's actual sampling density, rather than being tuned to this benchmark.

Finally, one data-preparation detail specific to this benchmark: projecting the raw point cloud onto the 2D (azimuth, elevation) grid is not exact, since beam-pointing tolerance means the same physical laser does not always report at precisely the same elevation angle across azimuth columns, leaving sparse single-cell holes even where the true surface is continuous. We fill these at ground-truth preparation time from the nearest valid neighbor, with the label inherited from the same donor cell as the input -- a physically valid imputation bounded to a small fill radius, not a synthetic augmentation.

\paragraph{Ground (SemanticKITTI road)} No public benchmark in this literature isolates drivable-road quality alongside curb or lane labels, so a directly citable joint-task baseline does not exist for the comparison Table~\ref{tab:ground} reports. We cite the road-class IoU Cylinder3D~\cite{cylinder3d} reports for itself and a few other published methods in its own SemanticKITTI test-set comparison, rather than retrain a general-purpose 3D segmentation backbone ourselves. \methodname{} is evaluated under the same, unmerged road-only class definition (SemanticKITTI label ID 40 only, matching Cylinder3D's own ``road'' class -- see Section~\ref{sec:datasets:public}) on our own held-out validation split rather than the official SemanticKITTI test split. This is not a matter of convenience: curb annotations exist only on sequences 00-10, where CurbNet~\cite{curbnet} added them to build 3D-Curb. \methodname{} predicts ground, curb, and lane jointly and needs curb ground truth to evaluate correctly, so the only split it can be scored on is the curb-labelled one -- the same 00-10 sequences (with the same held-out 02/03/07 split) used throughout.
\begin{table}[tbh!]
  \centering
  \small
  \begin{tabularx}{\columnwidth}{X c c c}
    \hline
    Method & Road IoU & FPS$^\dagger$ & Input grid\\
    \hline
    RandLA-Net~\cite{randlanet2020} & 0.904 & 22 & n/a \\
    PolarNet~\cite{polarnet2020} & 0.908 & 16.2 & $480\times360\times32$ \\
    Cylinder3D~\cite{cylinder3d} & 0.912 & n/r & $480\times360\times32$ \\
    SqueezeSegV3~\cite{squeezesegv3} & 0.917 & 7 & $64\times2048$ \\
    DarkNet53~\cite{rangenetpp} & 0.918 & 12$^{*}$ & n/r \\
    RangeNet++~\cite{rangenetpp} & 0.918 & n/r$^{*}$ & n/r \\
    \hline
    \methodname{} (ours) & \textbf{0.961} & \textbf{1445.4} & {$64\times683$} \\
    \hline
  \end{tabularx}
  \caption{Drivable-road (ground) detection on SemanticKITTI, road-class IoU under label ID 40. Baseline IoU figures are Cylinder3D's own reported comparison~\cite{cylinder3d}; \methodname{} is evaluated on our own held-out split. n/a = not applicable (RandLA-Net operates directly on raw points, with no fixed input grid).{\footnotesize $^{*}$DarkNet53/RangeNet++ share the same backbone, differing only by an added kNN post-processing step; the 12 FPS figure is as reproduced in SqueezeSegV3's own comparison table~\cite{squeezesegv3}, no independent number for RangeNet++ variant. $^{\dagger}$As reported by the original authors on different hardware; indicative only.}} 
  \label{tab:ground}
\end{table}

\methodname{} reaches 0.961 road IoU -- exceeding every method in this published field, including Cylinder3D (0.912) -- using a far smaller and cheaper model. Every method in Table~\ref{tab:ground} is a full 3D scene-segmentation network, classifying the complete point cloud into all $\sim$19 SemanticKITTI categories in one voxel-based or point-wise pass over the whole scene; \methodname{} is a single lightweight 2D FV pass producing only the three classes a planner needs. We further quantify and compare \methodname{}'s computing cost with the Cepton Ultra dataset resolution in Section~\ref{sec:experiments:latency}.

\subsection{Joint detection on high-resolution data}
\label{sec:experiments:joint}
The parity results above are established one task at a time, because most public benchmarks are annotated for one task only. The defining property of \methodname{} -- that a single forward pass yields ground, curb, and lane-marking outputs together -- can therefore only be measured where all three are labelled on the same frames, which is the Cepton Ultra data\cite{tan2026culagnet}. Table~\ref{tab:joint} reports all three tasks evaluated jointly on these frames, each under the same metric used for its public counterpart, so the columns remain comparable to Tables~\ref{tab:lane}--\ref{tab:ground}. These are the numbers that substantiate the joint claim directly: a single model, evaluated once, accounted for on all three outputs simultaneously.

\begin{table}[h!]
  \centering
  \small
    \begin{tabularx}{\columnwidth}{X|c|c|c}
    \hline
    Model                 & G-IoU & C-F1           & L-F1           \\ \hline
    \methodname{} (Single pass) & {0.89}  & 0.77/ \textbf{0.91} & 0.87 / \textbf{0.92} \\ \hline
    \end{tabularx}
  \caption{Joint ground, curb, and lane-marking detection by a single \methodname{} forward pass on the high-resolution Cepton Ultra evaluation set, each task under the metric native to its public benchmark. No baseline appears because the published methods are single-task and cannot produce all three outputs.}
  \label{tab:joint}
\end{table}

\begin{figure}[h!]
  \centering
  \includegraphics[width=\columnwidth]{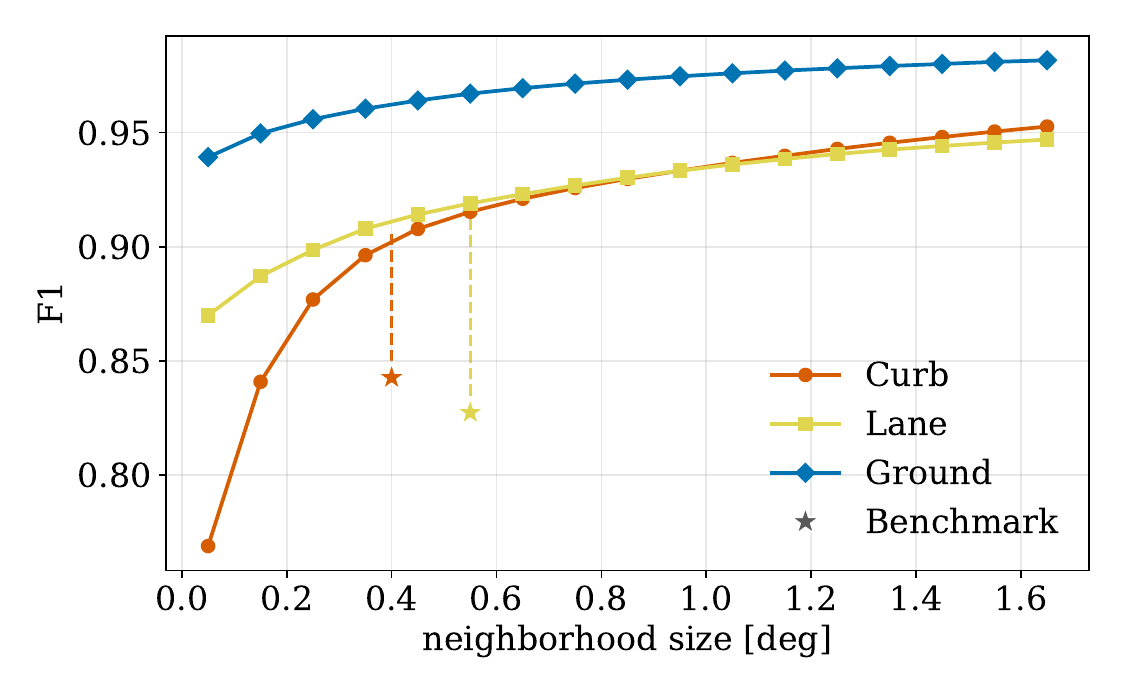}
  \caption{Curb, lane, and ground F1 as a function of the matching neighborhood, expressed as the vertical neighborhood tolerance size the kernel spans, on the Cepton Ultra data. The hollow markers place each public benchmark at its own effective vertical angular resolution, so a benchmark F1 is read against ours \emph{at the same physical tolerance} rather than at an incomparable pixel count -- this is how the matching-kernel (bold) figures in Table~\ref{tab:joint} are obtained. The benchmark F1 numbers are for reference and visual guidance only since they are based on different dataset.}
  \label{fig:ang_f1}
\end{figure}

Each curb/lane entries in Table~\ref{tab:joint} carry two figures: the plain figure is the strict single-pixel F1 and the bold figure the matching-kernel F1 (Section~\ref{sec:datasets:metrics}). The bold figure is evaluated under the same public baselines' standard, and Fig.\ref{fig:ang_f1} shows how it is obtained. Because a fixed pixel neighborhood corresponds to a different physical tolerance on each sensor, we sweep the neighborhood and read F1 against the vertical angular resolution whose lateral sample spacing that neighborhood spans; each benchmark is then placed at its own effective vertical resolution (hollow markers), so our score and the benchmarks' are read at the same physical resolution rather than at the same pixel count. We match on the \emph{vertical} axis specifically because, as the axis-separated study in Section~\ref{sec:resolution} establishes, it is the vertical (along-track) resolution that governs thin-structure F1; the horizontal axis has more gradual decay until it coarsens past $\sim0.2^\circ$, and both the Cepton Ultra sensor and the benchmark sensors sit below that, so horizontal resolution is not the main contributor in this comparison. The gap between the plain and bold figures, together with the later introduced range-dependent tolerance, is examined in Section~\ref{sec:resolution}.

\subsection{Per-scene behavior}
\label{sec:experiments:perscene}
Because the Cepton Ultra set is divided into four scene types that deliberately differ in which structures are present, it also lets us read off where each output task matters. Table~\ref{tab:perscene} breaks the joint result down by scene. The structure is the point: residential streets carry curbs but very few lane markings, highways are lane-dense and curb-dense, residential and suburban scenes contain drivable grounds extending sideways, while highway and city roads are mostly in forward direction. A scene where a task is structurally absent is marked accordingly. This is the empirical form of the argument made in Section~\ref{sec:datasets:ours} for emitting all three outputs from one network: a curb-only detector is simply blind in the scenes that lack its single target, whereas the joint model degrades gracefully to whichever structures a given scene actually contains.

\begin{table}[h!]
  \centering
  \small
  \begin{tabularx}{\columnwidth}{X c c c}
    \hline
    Scene & G-IoU & C-F1 & L-F1 \\
    \hline
    Highway       & 0.93 & 0.77 / \textbf{0.91} & 0.92 / \textbf{0.97} \\
    Suburban      & 0.94 & 0.79 / \textbf{0.92} & 0.90 / \textbf{0.95} \\  
    Residential   & 0.87 & 0.74 / \textbf{0.89} & 0.85 / \textbf{0.90} \\
    City          & 0.83 & 0.78 / \textbf{0.92} & 0.77 / \textbf{0.86} \\
    \hline
  \end{tabularx}
  \caption{Per-scene performance on the Cepton Ultra set (Ground IoU, Curb F1, Lane F1).  }
  \label{tab:perscene}
\end{table}

\subsection{Latency and complexity}
\label{sec:experiments:latency}
Contribution~\ref{contrib:joint} claims not only single parity but that the joint formulation is far cheaper than its single-task alternative. Table~\ref{tab:latency} makes the comparison concrete. \methodname{} produces all three outputs in a single forward pass in 1.65~ms per frame (604.4~FPS) on RTX 5070 Ti; the specialized baselines each produce one output and must be run in series to cover the same three tasks, so the relevant comparison is \methodname{}'s single pass against the sum of three single-task passes.
We report the baseline frame rates as published by their original authors, on their original hardware, and treat them as indicative rather than as a controlled head-to-head: a hardware-matched re-benchmark of every baseline is beyond the scope of this work. We are comfortable doing so here only because the gap is not marginal. \methodname{}'s per-frame cost is lower than any single one of the published detectors by 1--2 orders of magnitude with input grid size of the same order of magnitude, so even before accounting for the fact that covering all three tasks would require running three of them, the joint model is already the faster system. 

\begin{table}[h!]
  \centering
  \small
  \setlength{\tabcolsep}{4pt}
  \begin{tabularx}{\columnwidth}{l c c c l}
    \hline
    Method & Task(s) & FPS$^{\dagger}$ & Input grid & Hardware \\
    \hline
    LLDN-GFC~\cite{klane}        & Lane  & 5.70  & 1152$\times$1152 & RTX\,3090\,Ti \\
    RLLDN-LCR~\cite{rowwiselane} & Lane  & 6.30  & 1152$\times$1152 & RTX\,3090\,Ti \\
    LLFormer4D~\cite{llformer4d} & Lane  & 16.03 & n/r & RTX\,3090\,Ti \\
    CurbNet~\cite{curbnet}       & Curb  & 20.69   & n/r & RTX\,3090 \\
    PolarNet~\cite{polarnet2020}    & Ground & 16.2  & 480$\times$360$\times$32 & n/r \\
    RandLA-Net~\cite{randlanet2020} & Ground & 22 & n/a & RTX\,2080\,Ti \\
    \hline
    \textbf{\methodname{} (ours)}        & \textbf{G/C/L} & \textbf{604.4}  & {520$\times$1600} & RTX\,5070\,Ti \\
    \hline
    
  \end{tabularx}
  \caption{Per-frame cost. \methodname{} covers all three tasks in one pass. \methodname{} FPS number is GPU compute time only (forward pass time of the network) {\footnotesize $^{\dagger}$As reported by the original authors on different hardware; indicative only.}}
  \label{tab:latency}
  \vspace{2pt}
  
\end{table}


\subsection{Physical factors affecting performance}
\label{sec:resolution}
Two factors dominate the F1 we report for the thin structures, and it is worth separating them because they are of very different sizes and of very different kinds. The first is physical -- how densely the sensor samples the structure, i.e.\ angular resolution -- and it is by far the larger lever. The second is a scoring choice -- how the tolerance neighborhood used to match predictions to labels is defined -- and, once the neighborhood size is fixed, whether that neighborhood is held constant in pixels or made range-dependent turns out to matter very little. We treat the two in turn.

\subsubsection{Angular resolution}
\label{sec:resolution:angres}
\begin{figure*}
  \centering
  \includegraphics[width=\textwidth]{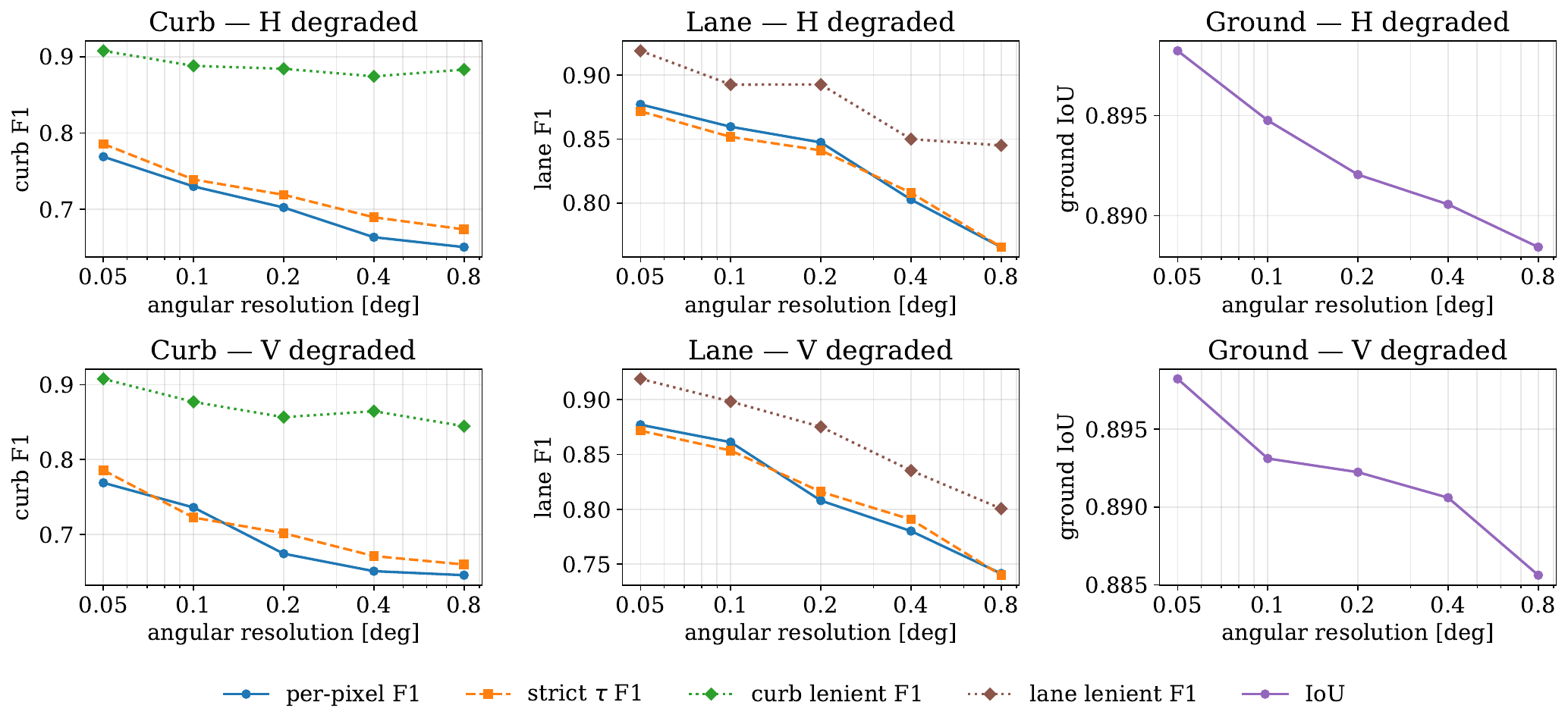}
  \caption{Independent-axis resolution degradation on the Cepton Ultra evaluation set. Top row degrades the horizontal (azimuth) axis, bottom row the vertical (elevation) axis, each from native $0.05^\circ$ to $0.8^\circ$ while the other axis is held at native. Columns are curb (F1), lane (F1), and ground (IoU); for the thin structures the three curves are the strict per-pixel F1, the strict F1 with the range-dependent $\tau(r)$ tolerance applied, and the lenient F1 (the benchmark-style neighborhood, without $\tau(r)$) of Section~\ref{sec:datasets:metrics}.}
  \label{fig:res-degrade}
  \vspace{-.25cm}
\end{figure*}

A structure can be detected only as long as the sensor places samples on it. How quickly accuracy falls as angular resolution coarsens is therefore not a property of the network alone but of the target's physical geometry: its characteristic size, its continuity along its length, and its orientation relative to the two sampling axes. We test this directly by degrading horizontal and vertical resolution independently from the native $0.05^\circ$, one axis at a time, holding the other at native -- a separation only the Cepton Ultra sensor's headroom makes possible.

\paragraph{Reporting metric} Before reading the degradation curves, we fix what ``accuracy'' means for the thin structures. Each panel plots three scores of the same predictions (Section~\ref{sec:datasets:metrics}): 1. a strict per-pixel F1 (the strictest, single-pixel match); 2. a strict F1 with the range-dependent $\tau(r)$ tolerance applied, which forgives only the geometrically meaningless shrinkage of one pixel's ground footprint with range; 3. and a lenient F1, the benchmark-style neighborhood match that does not penalize a prediction for being a pixel or two wider than the hand-drawn label, provided it covers the labelled structure. Two facts stand out immediately and are developed in Section~\ref{sec:resolution:tau}: the per-pixel and $\tau(r)$ curves nearly coincide, so the range tolerance is a minor effect, whereas the lenient curve sits well above both -- for curbs, 0.77 per-pixel versus 0.91 lenient at native resolution, and a larger gap still for lanes. That larger gap is informative rather than cosmetic: it is dominated by predictions slightly thicker than the label, not by missed structures or false alarms, and for a downstream planner a curb or lane predicted one pixel too wide is a correct detection. The lenient score is therefore the application-relevant figure and the one comparable to the benchmarks; we report all three so the reader can see which effect each accounts for. The degradation \emph{trends} below are qualitatively identical under all three.

\paragraph{Geometry sets the degradation rate} Fig.\ref{fig:res-degrade} shows the result, and the contrast between structures is the point. Curbs degrade gently along either axis: a curb is a long, continuous, physically large height step, so coarser sampling still lands points on it, and the lenient score decays gradually with increasing angular resolution up to 0.8 deg. Lane markings degrade far more steeply: painted lanes are short, broken dashes separated by gaps, so as the sampling pitch grows it begins to fall between dashes rather than on them, and whole segments vanish from the input -- lenient F1 falls from 0.92 toward 0.80 at the coarsest vertical setting. Ground is the most robust of the three, a smooth, spatially redundant surface that any sparse sampling still captures; its IoU stays near 0.89 throughout. The ordering -- ground most robust, then curbs, then lanes -- tracks little about the network architecture and everything about the physical scale and continuity of what is being detected.

\paragraph{Orientation sets the axis asymmetry} Within each structure, the two axes do not matter equally, and the direction of the asymmetry follows the structures' orientation rather than any property of the network. Curbs and lane markings both predominantly run longitudinally, extended along the direction of travel; vertical (along-track) sampling is what preserves most of their continuity down that length, so degrading the vertical axis costs more than degrading the horizontal one by a similar factor. The effect is mild for the already-robust curb but pronounced for lanes, where losing along-track samples skips whole dashes: at the coarsest setting, lenient lane F1 is 0.85 under horizontal degradation but 0.80 under vertical. We present this as physical intuition consistent with the measured curves, not as a separately proven claim; the aggregate scores cannot, on their own, distinguish it from other secondary effects. What the curves do establish unambiguously is that resolution sensitivity is governed by target geometry.

\subsubsection{Tolerance neighborhood}
\label{sec:resolution:tau}
The resolution study above holds the scoring rule fixed and varies the physics. This part does the reverse: it holds the predictions fixed and asks how much the choice of tolerance neighborhood moves the F1. The answer is that the \emph{size} of the neighborhood is a large lever while its \emph{range-dependence} is a small one, and separating the two is what lets our numbers be compared to the benchmarks' on equal terms.

\paragraph{Neighborhood size is the dominant lever} A tolerance neighborhood set in pixels means a different physical distance at every range, because a LiDAR's angular sampling makes one pixel's ground footprint grow with distance -- about $0.9$~cm laterally at $10$~m but $8.7$~cm at $100$~m for the $0.05^\circ$ grid. This is why the matching-kernel comparison of Fig.\ref{fig:ang_f1} is expressed in physical rather than pixel terms: each benchmark applies its own small structuring element (for instance the $3\times3$ neighborhood in K-Lane's evaluation~\cite{klane}) on a coarser sensor, which corresponds to a larger \emph{physical} tolerance than the same pixel count on ours, so a fair comparison reads each method at its own effective angular resolution. The steepness of those curves in the sub-$0.2^\circ$ range -- where both our sensor and the benchmark sensors sit -- is what makes the neighborhood choice the single largest factor in the headline F1 for the thin structures. It is a scoring convention, not a detection difference.

\paragraph{Making the tolerance range-fair changes little} A natural refinement is to make the tolerance range-dependent rather than a fixed pixel count, matching predictions to labels in the ground plane within
\begin{equation}
  \tau(r) = \max\!\big(\tau_{\text{floor}},\; \alpha \, r \, \Delta\theta\big),
  \label{eq:tau}
\end{equation}
where $r$ is the point's range, $\Delta\theta$ the angular resolution of the sensor, $\alpha\,r\,\Delta\theta$ the local lateral sample spacing (with $\alpha=3$ setting the allowed slack), and $\tau_{\text{floor}}=0.1$~m a near-field floor at the decimeter lateral accuracy first-principles analyses identify for in-lane control~\cite{reid2019localization,hdmapnet,maptr,blumberg2025impact}. This removes the range bias in principle, but in our data its effect on the aggregate F1 is small: at a fixed neighborhood size, the strict per-pixel and strict-$\tau(r)$ curves in Fig.~\ref{fig:res-degrade} sit almost on top of each other for both curb and lane, at every degradation level. The reason is that most curb and lane points sit in the near-to-mid field where the floor $\tau_{\text{floor}}$ dominates and the range-dependent term has not yet opened up. We therefore keep a single headline convention -- the matching-kernel score already used for the benchmark comparison -- rather than introduce a separate $\tau(r)$-based number, and treat the range-dependent $\tau(r)$ only as a robustness check confirming the fixed neighborhood is not quietly range-biasing the comparison. The practical conclusion is the one this subsection opened with: choose the neighborhood to match the benchmark's physical tolerance, and the residual choice between a pixel-fixed and a range-fair kernel is second-order.

\subsection{Architecture and training factors}
\label{sec:ablation:component}
The remaining ablations isolate which design choices the result actually depends on. Two of them change the outcome substantially; the rest, spanning capacity and precision settings, leave it essentially unchanged, which is itself a useful finding because it means the cheaper setting can be adopted without cost.

\paragraph{The factors that matter} The decisive choices are the presence of each stage and the placement of the geometric channels each stage needs, and they separate cleanly by axis. For Stage~1, the azimuthal height gradient $\partial_w z$ is what carries the transverse curb signal into the otherwise column-wise 1D pass (Section~\ref{sec:method:input}); removing it collapses the pseudo-2D advantage and curb accuracy falls sharply. For Stage~2, the geometric ground-height channels -- the reference $z$ and its per-column residual, together with the signed vertical step $\partial_h z$ -- are what let the refiner separate drivable ground and curb from elevated clutter; removing them degrades ground and curb correspondingly. The two stages are complementary rather than redundant: Stage~1 alone leaves the per-column features insufficiently grouped across azimuth, while Stage~2 alone lacks the within-column evidence Stage~1 extracts, and only the full Stage~1+2 pipeline reaches the reported accuracy. Notably, supplying the Stage~2 geometric channels ($z$, residual, $\partial_h z$) early -- as additional Stage~1 inputs -- gave little further benefit, which is why they enter at Stage~2, where they are cheapest to compute and directly adjacent to the cross-column mixing that uses them. 

\paragraph{Factors that do not matter} We additionally swept the settings that govern Stage~2's capacity and the model's numerical precision, and found accuracy on all three tasks to be essentially flat across them. The ablation varies the refiner dense-block depth ($2\times$/$4\times$/$6\times$), the Stage~2 spatial scale factor ($1.0$/$0.75$/$0.5$/$0.25$), the Stage~1 feature width ($32$/$24$/$16$ channels), the Stage~2 feature-compression width ($16$/$12$/$8$ channels), and the inference precision (FP32 versus FP16). Because none of these is accuracy-critical, we adopt the moderate configuration in each case -- the light widths, the aggressive Stage~2 downscaling, and FP16 inference -- which is what realizes the latency reported in Section~\ref{sec:experiments:latency} without measurable accuracy loss. This insensitivity is consistent with the picture above: once the within-column features and the geometric ground-height channels are in place, the model's accuracy is dominated by where its information comes from, not by the remaining capacity of the refiner that cleans it up.

\section{Results and Discussion}
\label{sec:discussion}
\subsection{Qualitative results}
\label{sec:discussion:qualitative}
\begin{figure*}[h!]
\vspace{-3pt}
  \centering
  \includegraphics[width=\textwidth]{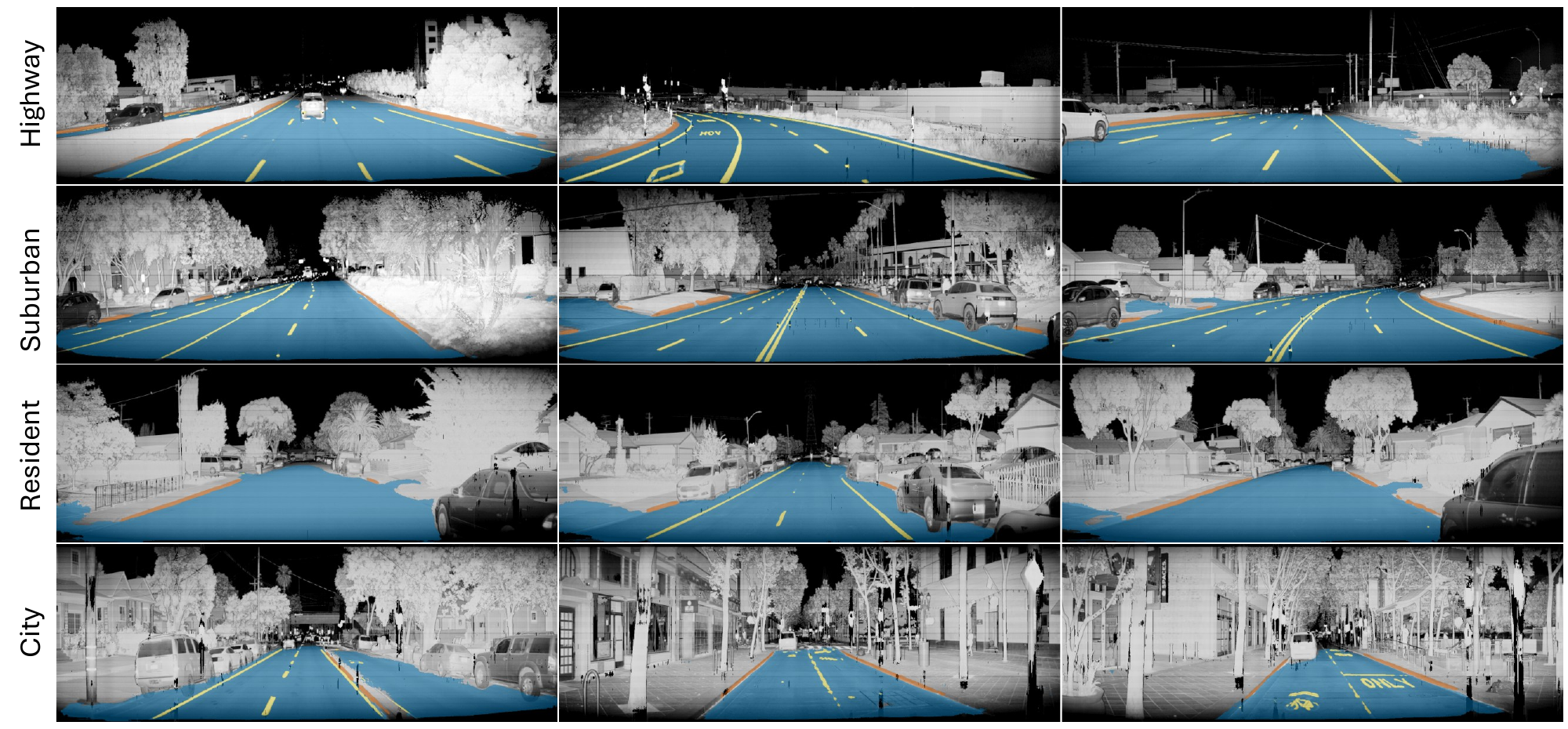}
  \caption{Qualitative joint detection across representative Cepton Ultra scenes. For each scene, the intensity image overlaid \methodname{}'s single-pass prediction of all three structures: ground in blue, curb in orange, and lane markings in yellow.}
  \label{fig:qualitative}
  \vspace{-.25cm}
\end{figure*}
Fig.~\ref{fig:qualitative} shows \methodname{}'s output across the four scene types of the Cepton Ultra set. Each plot shows the input intensity image with the network's joint prediction overlaid, with the three structures rendered in distinct colors. Two things are visible that the aggregate numbers cannot convey. First, the three outputs are spatially consistent with one another -- curbs trace the lateral terminations of the predicted ground surface, and lane markings fall within the region the curbs bound -- which is the qualitative counterpart of the joint formulation discussed below. Second, the per-scene structure of Table~\ref{tab:perscene} shows different distribution of curb, lane and ground. The model emits only the structures each scene actually contains rather than hallucinating absent ones.

\subsection{Matching computation to physical signature}
\label{sec:discussion:principle}
The resolution ablation in Section~\ref{sec:resolution} is, at face value, a statement about one network on one sensor; its real interest is as an instance of a more general design principle. Every physical structure a perception system must detect leaves a discriminating signature with a characteristic spatial scale and a characteristic orientation: a curb is a height step resolved over $\sim$10 cm in the transverse direction; a lane marking is a reflectance contrast over a marking-width; drivable ground is a smoothness cue spread over meters in every direction. The operator best suited to recover each signature is the one whose receptive field and dominant axis are matched to that signature's scale and orientation -- in effect, a learned matched filter shaped by the physics of the target rather than chosen by architectural convention. Seen this way, the resolution sensitivities we measure are not the principle itself but its consequence for these particular structures. Two scales matter: the short transverse extent of the local signature, captured here by azimuth-gradient inputs, and the longer longitudinal extent over which a structure must be integrated to be confirmed. The latter is what the elevation-axis degradation probes, and it is why coarsening that axis past a structure's longitudinal scale -- soonest for the finely-broken lane dashes -- costs the most accuracy, while the robust, continuous curb and the spatially redundant ground tolerate it. The same reasoning -- ask what is being detected, what its physical signature looks like, and what kernel shape and extent that signature implies -- applies well beyond ground, curbs, and lane markings, to any structured roadway object with a characteristic geometry, and we offer it as the more transferable contribution of this work: a way of connecting the purely formal operations of a network to physical intuition about the scene.

\subsection{Why joint detection is the natural formulation}
\label{sec:discussion:joint}
The three tasks are not merely convenient to bundle, they are mutually constraining, because they describe one physical configuration from three angles. A curb is, almost definitionally, where the drivable ground terminates laterally -- a ground edge -- so a curb prediction and a ground-boundary prediction are statements about the same line in the world. lane markings lie on the drivable surface and are bounded by it, so a lane hypothesis is constrained by where the ground and curbs place that surface. A model that predicts the three jointly can exploit these dependencies as consistency: a lane marking predicted outside the ground region, or a curb that does not coincide with a ground boundary, is internally contradictory in a way an independent specialist cannot detect. This is a stronger statement than the efficiency argument of Section~\ref{sec:experiments:latency}: beyond sharing computation, the joint model has access to context that improves each task. It also degrades more gracefully across scenes -- as the per-scene results show, a specialist is simply blind in scenes lacking its single target, whereas the joint model always reports whatever structures are present. Sharing one geometric reference frame across the three problems is therefore not an engineering shortcut but a faithful reflection of how the structures relate in the physical scene.

\subsection{Reproducibility by design}
\label{sec:discussion:repro}
A final note on method. The two-tier evaluation described in Section~\ref{sec:datasets:repro} -- comparative claims anchored to public benchmarks, proprietary data confined to the claims that genuinely require high angular resolution and verified publicly wherever possible -- is not a workaround forced by the commercial data but a deliberate structure. We regard it as the appropriate way to publish industrial perception results: it lets a system trained on data others cannot obtain still make claims that others can check, by ensuring the checkable claims never depend on the unobtainable data. We offer this separation as a transferable template for reporting perception work with a proprietary basis, not merely as a defense of this paper's evidence.

\subsection{Scope choices and limitations}
\label{sec:discussion:scope}
Several apparent restrictions of our setup are deliberate choices rather than limitations, and we state them explicitly. \methodname{} operates on a single FV scan, but the FV is not a lossy projection here: every pixel retains its originating $(x,y,z)$ coordinates, so the output lifts without loss to a 3D point cloud or a BEV representation -- a property we already rely on to score predictions in the point domain against the 3D-Curb benchmark (Section~\ref{sec:datasets:public}). The network is also single-scan, using no temporal fusion; this is a choice in favor of the lowest possible per-frame latency and a self-contained claim, and temporal aggregation -- which some lane methods adopt -- remains available as a straightforward extension rather than a prerequisite. The use of proprietary training data, addressed in Section~\ref{sec:datasets:repro}, is likewise a deliberate trade made tolerable by the reproducibility structure above.

The one restriction that readers should be aware is the label representation. Because \methodname{} predicts and trains in the FV, its supervision must also be provided per-pixel in the FV, whereas the public benchmarks we validate on annotate in BEV. Converting those labels back to the FV is not automatic: the 3D point clouds of the older 64-beam spinning sensors are not uniformly sampled, so reprojecting BEV annotations into a dense FV image leaves gaps and ambiguities that require targeted relabeling and cleanup. We perform this cleanup and release the resulting FV labels (Section~\ref{sec:datasets:repro})\cite{tan2026culagnet}, so the cost is borne once rather than by each user; but anyone adapting a new BEV-annotated benchmark to this representation should expect the same conversion step. This is a soft limitation of the FV supervision requirement, not of the method itself, and it does not affect the losslessness of the prediction.

Finally, while \methodname{} underlies part of a commercial perception product, the results reported here characterize it as a working system rather than one validated to the standards of large-scale safety-critical deployment. Establishing the reliability and generalization expected of a deployed perception stack would call for broader scene and data coverage beyond the datasets used here; we regard that as engineering scale-up rather than a change to the approach.

\section{Summary}
\label{sec:summary}
We introduced \methodname{}, the first (published) network to detect curbs, lane markings and drivable ground jointly from a single LiDAR scan in one forward pass. Rather than treating the three as unrelated tasks, we exploited the fact that they describe one physical scene from three angles, and we aligned the network's computation with the physical structure of the evidence: a local signature expressed across azimuth, captured by a 1D operator running along the orthogonal elevation axis with azimuth-gradient inputs, and a more global longitudinal context that a small refiner reintroduces to group local candidates into structures. Independent degradation of the two sampling axes indicates that each structure's robustness to coarser sampling is governed by its own physical scale and continuity. This asymmetric design -- together with a ground-height reference derived geometrically from range inside the network, removing the need either to re-derive that geometry with learned capacity or to depend on an external ground prior -- is what lets \methodname{} match specialized single-task baselines on each task while running in 1.65~ms/frame (604.4~FPS) with 520$\times$1600 input pixel grid size. The broader idea we take from this is that the right operator for a detection task can be read off from the physical signature of the structure being detected -- its characteristic scale and orientation -- a principle that connects the formal machinery of a network to physical intuition about the scene, and that we expect to apply well beyond the three road structures studied here.

\section*{Conflict of Interest}
S.T, Z.Y, N.Y, Y.W and Z.L are affiliated with Cepton, Inc., a Koito company subsidiary engaged in designing and manufacturing laser ranging devices. The authors declare no other competing interests.

\bibliographystyle{IEEEtran}
\bibliography{reference}

\end{document}